\documentclass[final,3p,times]{elsarticle}
\usepackage{amsmath, amssymb, amsthm}
\usepackage{geometry}
\usepackage{url}
\usepackage{color}
\usepackage{bm}
\usepackage{bbold}
\usepackage{algorithm}
\usepackage{algorithmic}
\usepackage{caption}
\usepackage{subcaption}
\usepackage{float}
\usepackage{accents}

\font\pppppcarac=ptmr8y at 5pt
\font\ppppcarac=ptmr8y at 6pt
\font\pppcarac=ptmr8y at 7pt

\font\pcarac=ptmr8y at 9pt

\font\bf=ptmb8y at 10pt

\newcommand{\bfX}{{\textbf{X}}}
\newcommand{\bfY}{{\textbf{Y}}}

\newcommand{\bfx}{{\textbf{x}}}
\newcommand{\bfy}{{\textbf{y}}}

\newcommand{\bfzero}{{ \hbox{\bf 0} }}

\newcommand{\bfeta}{{\bm{\eta}}}
\newcommand{\bftheta}{{\bm{\theta}}}

\newcommand{\NN}{{\mathbb{N}}}

\newcommand{\RR}{{\mathbb{R}}}

\newcommand{\XX}{{\mathbb{X}}}
\newcommand{\YY}{{\mathbb{Y}}}

\newcommand{\xx}{{\mathbb{x}}}
\newcommand{\yy}{{\mathbb{y}}}

\newcommand{\curD}{{\mathcal{D}}}

\newcommand{\curJ}{{\mathcal{J}}}
\newcommand{\curK}{{\mathcal{K}}}

\newcommand{\curM}{{\mathcal{M}}}
\usepackage{mathrsfs}
\newcommand{\curC}{{\mathscr{C}}}       % curvilinear font different from \matcal C
\newcommand{\curS}{{\mathscr{S}}}       % curvilinear font different from \matcal S
\newcommand{\CE}{\hbox{{\pcarac CE}}}

\newcommand{\Data}{{\hbox{\ppppcarac Data}}}

\newcommand{\EPNNpp}{{\hbox{\pppppcarac EPNN}}}

\newcommand{\ppin}{{\hbox{{\pppppcarac in}}}}

\newcommand{\LLMpp}{{\hbox{\pppppcarac LLM}}}

\newcommand{\KL}{\hbox{{\pcarac KL}}}

\newcommand{\ppout}{{\hbox{{\pppppcarac out}}}}

\newcommand{\pref}{{\hbox{{\ppppcarac ref}}}}

\newcommand{\SKMpp}{{\hbox{\pppppcarac SKM}}}

\newcommand{\psim}{{\hbox{{\ppppcarac sim}}}}

\newcommand{\trainingp}{{\hbox{{\pppcarac train}}}}

\newtheorem{proposition}{Proposition}

\numberwithin{equation}{section}

\title{A probabilistic operator framework for epistemological control in large language models}

\author[1]{Christian Soize \corref{cor1}}
\ead{christian.soize@univ-eiffel.fr}
\cortext[cor1]{Corresponding author: C. Soize, christian.soize@univ-eiffel.fr}
\address[1]{Universit\'e Gustave Eiffel, MSME UMR 8208, 5 bd Descartes, 77454 Marne-la-Vall\'ee, France}

\date{November 2026}

\begin{document}
\begin{frontmatter}

\begin{abstract}
Large language models generate linguistic representations conditional on their input. Their design, however, does not by itself ensure that the resulting conditional probability measures are epistemologically admissible. Probabilistic calibration addresses predictive uncertainty, but even a calibrated distribution may fail to meet a physical, structural, or domain-specific constraint.
We propose a framework based on probabilistic operators for epistemological control within generative systems, in which we introduce a stochastic knowledge model (SKM) that leverages selected sources to define admissible conditional probability measures. An intrinsically stochastic neural architecture, termed an Epistemic Probabilistic Neural Network (EPNN), is trained with a criterion that combines the negative log-likelihood of observed targets with an SKM cross-entropy term. At the population level, this criterion fits the EPNN family of predictive conditional densities to a convex mixture of the data and SKM conditional densities by minimizing the Kullback--Leibler divergence from the mixture to the model. When grafted onto a large language model, the trained EPNN modulates the induced proposal probability measure in observation space without altering the internal linguistic architecture. Epistemological control is therefore implemented at the level of conditional probability measures rather than individual realizations. We formalize the conceptual architecture and discuss extensions.
\end{abstract}


\end{frontmatter}

\section{Introduction}
\label{Section1}

\subsection{Motivation and Problem Statement}
\label{Section1.1}
Large language models (LLMs) are powerful conditional generators of linguistic representations \cite{Kumar2024}. However, the conditional probability distributions induced by such models are not intrinsically constrained to satisfy epistemological admissibility requirements, such as compatibility with physical principles, structural constraints, or domain-specific validity criteria. An output may be linguistically plausible while the underlying conditional measure assigns non-negligible probability mass to inadmissible outcomes, a phenomenon extensively discussed in the literature on hallucination and factual inconsistency in neural language generation \cite{Ji2023,Huang2025}.
Existing mitigation strategies largely operate at the level of realizations. Prompting and instruction tuning guide the apparent model behavior  \cite{Zhang2026}, whereas fine-tuning and preference optimization change the learned conditional measure without explicitly imposing non-linguistic admissibility \cite{Jiang2025}, and other methods have different aims, with Bayesian and ensemble methods primarily addressing calibration and uncertainty quantification \cite{Gawlikowski2023} and symbolic or fact-checking filters acting on outputs after generation \cite{Guo2022c}. A filter can enforce a support restriction on retained outputs, but more general requirements on the relative probabilities of admissible outcomes necessitate an explicit description of the induced conditional probability measure.
\subsection{Epistemological admissibility of conditional probability measures}
\label{Section1.2}
We propose a formulation of epistemological validity as an admissibility property of the conditional probability
measure induced on the observation space. Divergence functionals provide a mathematical language for comparing such measures \cite{AmariCichocki2010}, given that a specific text constitutes one realization. A system can be highly confident (or sharply concentrated) while remaining epistemologically invalid if its conditional probability measure places mass outside the admissible set.
Accordingly, the proposed control mechanism acts \emph{outside} the linguistic layer through a probabilistic operator that reweights conditional probability measures. This operator is trained to align with an admissible reference family of conditional probability measures derived from carefully selected knowledge sources.
\subsection{Probabilistic operator framework and grafting principle}
\label{Section1.3}
We introduce a two-component architecture. A \emph{Stochastic Knowledge Model} (SKM) specifies, for each query representation $\xx$, an admissible conditional probability measure in observation space. An \emph{Epistemic Probabilistic Neural Network} (EPNN), based on intrinsically stochastic neural operators, is trained using both observed targets and information-theoretic alignment with the SKM conditional probability measures. When grafted onto an LLM, the EPNN modulates the LLM-induced proposal probability measure in observation space without modifying the internal linguistic mechanism.
More precisely, the formulation is based on a finite-dimensional observation space $\RR^{n_\ppout}$ obtained from LLM outputs through a fixed measurable deterministic mapping, denoted abstractly by $\Phi$, so that each candidate realization produced by the LLM is represented by a vector $\yy = \Phi(\text{text})\in\RR^{n_\ppout}$. Likewise, the prompt and its context are represented through a fixed measurable deterministic query mapping, denoted abstractly by $\Psi$, so that the corresponding input vector is written
$\xx = \Psi(\text{prompt, context}) \in \RR^{n_\ppin}$. The probabilistic control developed in this paper is therefore formulated at the level of the induced conditional probability measures on $\RR^{n_\ppout}$.
The framework therefore depends on the two deterministic representations chosen in advance, one for the query and the other for the output in observation space. Without seeking to define epistemological admissibility in an absolute semantic sense, the framework defines and controls the admissibility of the conditional probability measures induced in the observation space associated with these representations. In particular, the mathematical content of the framework is linked to the requirement that the chosen representations preserve the epistemically relevant features that the Stochastic Knowledge Model is intended to encode.
\subsection{Novelty and contribution}
\label{Section1.4}
We propose an architecture for assessing and influencing the epistemological admissibility of the conditional probability measures induced by a language model. Existing methods for quantifying uncertainty and the choice of regularization heuristics are outside the scope of this contribution.
\paragraph{(i) Epistemological control at the level of conditional measures}
We take the conditional probability measure as the object of control. Epistemological validity is formulated as an admissibility property of conditional measures with regard to a carefully constructed knowledge base. The Stochastic Knowledge Model (SKM) defines a reference family of admissible conditional probability measures. The Epistemic Probabilistic Neural Network (EPNN) fits a family of predictive conditional densities to the observed targets and the SKM reference. These densities describe the output for each query, and the objective does not involve any joint observation of the outputs of a single random operator across multiple queries.
\paragraph{(ii) Intrinsic stochastic neural architectures as random operators}
The EPNN belongs to a class of intrinsically stochastic neural architectures generated from a low-dimensional hyperparameter vector $\bftheta$. Once $\bftheta$ is fixed, the entire random architecture — including neuron locations, connectivity graph, and sparse weight matrix — emerges from a probabilistic construction on a compact, boundaryless, multiply connected manifold. Therefore, the architecture itself generates the randomness without posterior sampling of parameters, a variational approximation, or the injection of exogenous noise. For deterministic input $\xx$, the output $\YY(\xx\,;\bftheta)$ is genuinely random, and the EPNN defines a random operator from $\RR^{n_\ppin}$ into $\RR^{n_\ppout}$. Such intrinsic random neural operators remain largely unexplored in the context of epistemological control of generative models.
\paragraph{(iii) Epistemological grafting as a hierarchical probabilistic coupling}
The proposed formulation combines the LLM, which generates candidate linguistic representations, with the SKM, which provides an admissible probability measure conditioned on knowledge, while the EPNN produces the operator that enables the alignment of these conditional probability measures. Training the EPNN externally allows its predictive density to modulate the proposal measure induced by the LLM while leaving the internal architecture of the language model intact. In this way the control acts through the alignment of probability measures and requires no heuristic decoding constraint.
\paragraph{(iv) A structural alternative to Bayesian parameter uncertainty}
Unlike Bayesian neural networks or ensemble-based uncertainty methods, the present framework does not interpret epistemic uncertainty as parameter uncertainty. The hyperparameter vector $\bftheta$ is not endowed with a prior probability measure, and no posterior inference is performed. The random weights form part of the construction of the random operator, and their joint probability measure is governed by the deterministic hyperparameter. This distinction leads to a structurally different notion of uncertainty, centered on admissibility of conditional probability measures rather than on dispersion of parameter estimates.\\

The framework brings together a knowledge model, an intrinsically stochastic network, and an external rule for weighting proposals from a large language model.
\subsection{Organization of the paper}
\label{Section1.5}
Section~\ref{Section2} introduces the SKM--EPNN architecture and specifies the admissible SKM conditional probability measures and the EPNN-induced family of predictive densities. Section~\ref{Section3} formulates the training objective and gives its finite-sample representation in terms of cross-entropies with respect to mixture measures. Section~\ref{Section4} deals with the mathematical structure of the epistemological projection and Section~\ref{Section5} describes the epistemological grafting protocol for modulating LLM-induced proposal probability measure. Section~\ref{Section6} discusses the scope and limitations of the framework and its possible extensions.
\subsection{Conventions for the variables, vectors, and matrices}
\label{Section1.6}
We use the following conventions throughout.\\

\noindent {\textit{Conventions for the variables, vectors, and matrices}}.\\
$x,\eta$: lower-case Latin or Greek letters are deterministic real variables.\\
$\bfx,\bfeta$: boldface lower-case Latin or Greek letters are deterministic vectors.\\
$X$: upper-case Latin letters are real-valued random variables.\\
$\bfX$: boldface upper-case Latin letters are vector-valued random variables.\\
$[x]$: lower-case Latin letters between brackets are deterministic matrices.\\
$[\bfX]$: boldface upper-case letters between brackets are matrix-valued random variables.\\

\noindent $\xx$: blackboard-bold lower-case letter is the deterministic input vector.\\
$\XX$: blackboard-bold upper-case letter is the random input vector.\\
$\yy$: blackboard-bold lower-case letter is a deterministic output in observation space.\\
$\YY(\xx\,;\bftheta)$: random output vector of the EPNN given input $\xx$ and hyperparameter $\bftheta$.\\
$\Psi$: measurable deterministic query representation map from the prompt--context space into $\RR^{n_\ppin}$.\\
$\Phi$: measurable deterministic observation representation map from the text-output space into $\RR^{n_\ppout}$.\\

\noindent $E$: mathematical expectation with respect to the underlying probability measure (explicit conditioning is indicated when needed).\\
$\NN$: set of natural numbers including $0$.\\
$\RR$: set of real numbers.\\
$\RR^m$: Euclidean vector space of dimension $m$.\\
$\Vert\,\bfx\,\Vert$: Euclidean norm of $\bfx$.\\

\noindent {\textit{Acronyms}}.\\

\noindent CE: cross-entropy.\\
EPNN: Epistemic Probabilistic Neural Network.\\
KL: Kullback--Leibler divergence.\\
LLM: Large Language Model.\\
NLL: negative log-likelihood.\\
PDF: probability density function.\\
SKM: Stochastic Knowledge Model.\\
\section{Overview of the SKM--EPNN Architecture}
\label{Section2}
In this paper, we propose that epistemological constraints must be imposed \emph{structurally}, through probabilistic mechanisms operating outside the linguistic layer. To this end, we introduce a framework in which an \textit{Epistemic Probabilistic Neural Network} (EPNN) is grafted onto an LLM as an external epistemic operator. The role of the LLM is deliberately restricted to that of a conditional generator of candidate representations, while the EPNN evaluates candidates using a predictive density fitted to the data and aligned with a \textit{Stochastic Knowledge Model} (SKM).

The two components that need to be specified are the \textit{Stochastic Knowledge Model} (SKM), which produces the reference, and the \textit{Epistemic Probabilistic Neural Network} (EPNN), which is fitted to the data and this reference.
In the LLM setting, the conditioning variable $\xx \in \RR^{n_\ppin}$ is a \emph{structured epistemic query representation} derived from the prompt and its context. More specifically, $\xx$ is a fixed-dimension vector that may encompass: (a) an embedding of the prompt or context, generated by an LLM; (b) metadata related to the task and domain (units, regimes, ontological labels, provenance indicators); and (c) retrieval features extracted from the developed knowledge base (for example, document or simulation identifiers, metrics derived from citation graphs, or structured fields). The mapping from raw linguistic context to $\xx$ is treated as an external, deterministic pre-processor and does not modify the internal LLM.
\paragraph{(i) Defining the SKM conditional probability measure}
The conditional probability measure of the $\RR^{n_\ppout}$-valued random variable $\bfY$ given $\xx\in\RR^{n_\ppin}$ is instantiated from a curated knowledge base $\curK$ that aggregates admissible sources (validated datasets, vetted references, certified simulation or experimental archives, and, when appropriate, expert-elicited priors) together with explicit uncertainty annotations.
For each query $\xx$, the SKM performs retrieval and aggregation on $\curK$ to construct a \emph{query-conditional} probability measure of the random output vector $\bfY$ with values in $\RR^{n_\ppout}$, conditional on $\XX=\xx$.
For a deterministic input $\xx$, this conditional probability measure is assumed to be absolutely continuous with respect to the Lebesgue measure $d\bfy$ on $\RR^{n_\ppout}$ and is written as
\begin{equation}\label{eq2.1}
P^{\,\SKMpp}_{\!\bfY\,\vert\,\XX}(d\bfy\,\vert\,\xx)  = p^\SKMpp_{\bfY\,\vert\,\XX}(\bfy\,\vert\,\xx)\, d\bfy \, .
\end{equation}
We assume that the family in Eq.~\eqref{eq2.1} defines a regular conditional probability kernel on $\RR^{n_\ppout}$ with respect to $\XX$. More precisely, for $P_\XX$-almost all $\xx\in\RR^{n_\ppin}$, the map $\bfy \mapsto p^\SKMpp_{\bfY\,\vert\,\XX}(\bfy\,\vert\,\xx)$ is Borel measurable, nonnegative, and satisfies
\begin{equation}\label{eq2.2}
\int_{\RR^{n_\ppout}} p^\SKMpp_{\bfY\,\vert\,\XX}(\bfy\,\vert\,\xx)\, d\bfy = 1\, .
\end{equation}
In addition, for every bounded Borel function $\varphi:\RR^{n_\ppout}\rightarrow\RR$, the map
\begin{equation}\label{eq2.3}
\xx \mapsto \int_{\RR^{n_\ppout}} \varphi(\bfy)\,p^\SKMpp_{\bfY\,\vert\,\XX}(\bfy\,\vert\,\xx)\, d\bfy
\end{equation}
is assumed Borel measurable. A jointly Borel measurable density version is used throughout, with the SKM construction specifying its values at prescribed queries. Whenever cross-entropy, Shannon entropy, or Kullback-Leibler functionals are invoked, we further assume the corresponding logarithmic integrability conditions. In particular, for $P_\XX$-almost all $\xx$,
\begin{equation}\label{eq2.4}
\int_{\RR^{n_\ppout}}
\vert \, \log p^\SKMpp_{\bfY\,\vert\,\XX}(\bfy\,\vert\,\xx)\, \vert
\,\,p^\SKMpp_{\bfY\,\vert\,\XX}(\bfy\,\vert\,\xx)\, d\bfy < +\infty\, .
\end{equation}
These assumptions ensure that the SKM-induced family of conditional measures is mathematically well posed and that the information-theoretic functionals used in Sections~\ref{Section3} and \ref{Section4} are properly defined.
This PDF is estimated on the retrieved records using, for example, a parametric family, a mixture model, a kernel estimator \cite{Hyndman1996}, or a learned conditional density model trained solely on $\curK$. The associated uncertainty reflects measurement noise, model discrepancy, source heterogeneity, and/or expert plausibility weights encoded in $\curK$. The SKM specifies the conditional probability measure of admissible outputs given the query representation, and any dependence on the LLM enters only through that representation.
\paragraph{(ii) Defining the EPNN conditional probability measure}
The EPNN is a fully stochastic, non-feedforward neural architecture defined on a compact, boundaryless, multiply connected manifold $\curS$ \cite{Soize2026a,Soize2027}. For a fixed hyperparameter $\bftheta \in \curC_\bftheta \subset \RR^{n_\bftheta}$, the pointwise variance of a latent Gaussian random field on $\curS$ \cite{Lindgren2011} determines the deterministic intensity of an inhomogeneous Poisson point process \cite{Kingman1967}.
The process and the field are independent at fixed $\bftheta$. Conditional on the prescribed neuron count, the locations are drawn with probability density proportional to this intensity relative to surface measure. Geodesic distances enter the sparsity mask, and the latent field evaluated at the neurons supplies the random weights.
Thus $\bftheta$ governs both the geometry distribution and the weight statistics.
For a deterministic input $\xx \in \RR^{n_\ppin}$, the random network induces a conditional probability measure for the output vector $\YY(\xx\,;\bftheta)$ in $\RR^{n_\ppout}$. Following Eq.~(2.6) of \cite{Soize2027}, we assume that this exact conditional probability measure admits a density with respect to $d\yy$. In the cited architecture, the output activation confines the exact output to $[-1,1]^{n_\ppout}$ in normalized coordinates, and we incorporate the chosen scaling into the query and observation representations so that the observed targets, SKM outputs, and EPNN predictions are all expressed in the same output coordinates. Denoting the exact support by $S^{\EPNNpp}_{\xx,\bftheta}$, we choose a density version that vanishes outside it and write
\begin{equation}\label{eq2.5}
P^{\,\EPNNpp}_{\YY \,\vert\,\XX}(d\yy \,\vert\, \xx \, ; \bftheta)
= p^{\EPNNpp,\mathrm{ex}}_{\YY \,\vert\, \XX}(\yy \,\vert\, \xx \, ; \bftheta)\, d\yy \, .
\end{equation}
The operational density follows Algorithm~1 and Eq.~(4.45) of \cite{Soize2027}. For each $\bftheta$, a reference draw fixes the neuron positions, the input and output index sets, and the sparsity mask. Further independent latent-field draws generate sparse weight matrices and output realizations for this geometry. A Gaussian kernel density estimate (KDE) constructed from these outputs approximates the predictive conditional probability density function on this reference geometry. Estimating the conditional probability measure in Eq.~\eqref{eq2.5} for fixed $\xx$ and $\bftheta$ would require averaging over realizations of the reference geometry as well. With a strictly positive bandwidth and strictly positive componentwise empirical scales, the KDE defines a conditional probability density function that is finite and strictly positive on all of $\RR^{n_\ppout}$, including outside the support $S^{\EPNNpp}_{\xx,\bftheta}$ of the exact conditional probability measure. In the training and grafting formulas we denote this operational density by $p^\EPNNpp_{\YY \,\vert\, \XX}(\yy \,\vert\, \xx \,; \bftheta)$. We use the same realizations of the underlying random variables at every evaluation, so that for a given dataset and simulation design the numerical criterion is a deterministic function of $\bftheta$.
For a deterministic input $\xx \in \RR^{n_\ppin}$ and a fixed hyperparameter $\bftheta$, the randomness of the architecture gives rise to a random output vector $\YY(\xx\, ;\bftheta)$ with values in $\RR^{n_\ppout}$. The random architecture thus induces a conditional probability measure for the output given $\XX=\xx$, which we assume admits a density with respect to $d\yy$. During training, we estimate $\bftheta$ using the operational predictive densities in the data and SKM alignment terms, without assigning a prior distribution to this hyperparameter.

In \cite{Soize2027}, a common Gaussian germ couples the fields of the stochastic boundary-value problem and the neural network. The present construction retains the random neural architecture and replaces the physical reference by an SKM kernel. This alignment of conditional probability measures also applies when the SKM is specified from curated observations and has no latent germ in common with the EPNN.
\section{Information-theoretic alignment and training}
\label{Section3}
\subsection{Training dataset and SKM conditional probability density function}
\label{Section3.1}
A training dataset consists of $n_d$ mutually independent input--output pairs and is defined as
\begin{equation} \label{eq3.1}
\curD_\trainingp = \{ (\xx^i,\yy^i) , \, i =1,\ldots, n_d\} \quad , \quad \xx^i\in \RR^{n_\ppin}
                        \quad , \quad \yy^i \in  \RR^{n_\ppout}\, ,
\end{equation}
where $\curD_\trainingp$ is a \emph{grounded epistemic training dataset} extracted from $\curK$ (and, where appropriate, from other datasets checked against the same admissibility criteria). In each pair $(\xx^i,\yy^i)$, the first entry $\xx^i$ gives the deterministic representation of the prompt and its context, including retrieval features from $\curK$, while the second entry $\yy^i$ gives a corresponding \emph{admissible target} in observation space (e.g., a vector of numerical values, a verified symbolic/semantic annotation mapped to $\RR^{n_\ppout}$, or a physically consistent quantity of interest). When the sources provide several admissible values for the same query $\xx^i$, the training pair may record either a prescribed summary statistic of these values or a single value from the sources as $\yy^i$. The SKM conditional density $p^\SKMpp_{\bfY\,\vert\,\XX}(\cdot\,\vert\,\xx^i)$ describes the remaining epistemic variability for that query.
The input $\xx^i$ is regarded as a realization of an $\RR^{n_\ppin}$-valued random variable $\XX$ with probability measure $P_\XX(d\xx)$ on $\RR^{n_\ppin}$, and $\{\xx^i, i=1,\ldots,n_d\}$ is assumed to be $n_d$ independent realizations of $\XX$.
For each input $\xx^i$, a single output $\yy^i \in \RR^{n_\ppout}$ is observed. The pairs $(\xx^i,\yy^i)$ are independent realizations of the random vector $(\XX,\bfY)$. The conditional probability measure of $\bfY$ given $\XX=\xx$ is denoted by $P^{\Data}_{\bfY\,\vert\,\XX}(d\bfy\,\vert\,\xx)$. This measure and $P^{\SKMpp}_{\bfY\,\vert\,\XX}(d\bfy\,\vert\,\xx)$ are defined on the same observation space under the same admissibility policy and may differ. Expectations of the reference outputs in the alignment term are taken with respect to the SKM conditional probability measure.
\subsection{Supervised training for EPNN as the EPNN--SKM coupling}
\label{Section3.2}
The supervised objective adapts the observation-space criterion in Section~2.2(ii), Eqs.~(2.12)--(2.15), of \cite{Soize2027}, with the SKM and the EPNN taking the roles of the stochastic boundary-value problem and the stochastic neural network, respectively. The resulting cost function is
\begin{equation}\label{eq3.2}
\curJ^\EPNNpp(\bftheta\, ; \alpha_{\rm{top}}) = \sum_{i=1}^{n_d} \left( - \log p^\EPNNpp_{\YY\vert\XX}(\yy^i \,\vert\, \xx^i ; \bftheta)
+ \alpha_{\rm{top}} \, \CE_i(\bftheta) \right),
\end{equation}
where $\alpha_{\rm{top}} \geq 0$ is a dimensionless coefficient of the SKM alignment term.
Equation~\eqref{eq3.2} fits the operational conditional densities with a single hyperparameter vector $\bftheta$ shared by all training inputs.
The component $\CE_i(\bftheta)$ of the alignment term is the cross-entropy of the EPNN predictive density with respect to the SKM conditional probability measure at $\xx^i$,
\begin{equation}\label{eq3.3}
\CE_i(\bftheta)
= - \int_{\RR^{n_\ppout}} p^\SKMpp_{\bfY \vert \XX}(\bfy \,\vert\, \xx^i) \log p^\EPNNpp_{\YY \vert \XX}(\bfy \,\vert\, \xx^i ; \bftheta) \, d\bfy
= - E^{\SKMpp}_{\bfY\vert\XX=\xx^i} \big\{\log p^\EPNNpp_{\YY \vert \XX}(\bfY \, \vert \, \xx^i \, ;\bftheta) \big\} \, ,
\end{equation}
which can be estimated by using $n_\psim$ independent realizations $\bfy^\ell(\xx^i)$ of $\bfY$ conditional on $\XX=\xx^i$
generated from the SKM conditional measure $P^{\,\SKMpp}_{\!\bfY\,\vert\,\XX}(d\bfy\,\vert\, \xx^i)$ with density $p^\SKMpp_{\bfY\,\vert\,\XX}(\cdot\,\vert\,\xx^i)$ with respect to $d\bfy$,
\begin{equation} \label{eq3.4}
\widehat{\CE}_i(\bftheta)
= - \frac{1}{n_\psim} \sum_{\ell=1}^{n_\psim}  \log p^\EPNNpp_{\YY \vert \XX}(\bfy^\ell(\xx^i)\, \vert \,\xx^i \, ;\bftheta)  \, .
\end{equation}
At input $\xx^i$, the data term uses $-\log p^\EPNNpp_{\YY\vert\XX}(\yy^i \,\vert\, \xx^i ; \bftheta)$, and the alignment term uses $\CE_i(\bftheta)$, the conditional expectation of the negative log predictive density under the SKM. When the SKM draws are independent of the simulations used to construct the operational EPNN density, Eq.~\eqref{eq3.4} is unbiased for $\CE_i(\bftheta)$ conditionally on that density.
Pointwise in $\xx$, the corresponding Kullback--Leibler divergence \cite{Kullback1951} admits the decomposition
\begin{equation}\label{eq3.5}
\KL ( p^\SKMpp_{\bfY \,\vert\, \XX}(\cdot \,\vert\, \xx) \, \Vert \, p^\EPNNpp_{\YY \,\vert\, \XX}(\cdot \,\vert\, \xx ; \bftheta) )
= - \mathrm{S} ( p^\SKMpp_{\bfY \,\vert\, \XX}(\cdot \,\vert\, \xx) ) + \CE (p^\SKMpp_{\bfY \,\vert\, \XX}(\cdot \,\vert\, \xx),
p^\EPNNpp_{\YY \,\vert\, \XX}(\cdot \,\vert\, \xx ; \bftheta) )\, ,
\end{equation}
where the differential Shannon entropy term depends solely on the SKM,
\begin{equation}\label{eq3.6}
\mathrm{S} ( p^\SKMpp_{\bfY \,\vert\, \XX}(\cdot \,\vert\, \xx) ) = - \int_{\RR^{n_\ppout}} p^\SKMpp_{\bfY \,\vert\, \XX}(\bfy \,\vert\, \xx) \,\log ( p^\SKMpp_{\bfY \,\vert\, \XX}(\bfy \,\vert\, \xx)  ) \, d\bfy =
- E^{\SKMpp}_{\bfY\vert\XX=\xx}\big\{\log \big( p^\SKMpp_{\bfY \,\vert\, \XX}(\bfY \,\vert\, \xx) \big)\big\}\, ,
\end{equation}
where and in the sequel, $\CE(q,p)=-\int_{\RR^{n_\ppout}} q(\bfy)\log p(\bfy)\,d\bfy$ is the cross-entropy functional, while $\CE_i(\bftheta)$ is the corresponding SKM $\, \to\, $ EPNN cross-entropy evaluated at input $\xx^i$.
Since the operational EPNN density is strictly positive, the SKM conditional probability measure in Eq.~\eqref{eq2.1} is absolutely continuous with respect to the conditional probability measure defined by this density. For $P_\XX$-almost all $\xx$, the Kullback--Leibler divergence in Eq.~\eqref{eq3.5} is finite by Eq.~\eqref{eq2.4} and the assumed integrability of $\bigl\vert\log p^\EPNNpp_{\YY\,\vert\,\XX}(\cdot\,\vert\,\xx\,;\bftheta)\bigr\vert$ with respect to the SKM conditional probability measure.
We use the term KL projection when the target is fixed in the first argument and the EPNN model varies in the second. The orientation matters because the divergence is asymmetric \cite{Csiszar1975}. For the full empirical objective, the exact finite-sample interpretation is the convex-mixture cross-entropy target given in Proposition~\ref{Proposition1}.
More precisely, for fixed input dimension $n_{\ppin}$ and output dimension $n_{\ppout}$,
the operational EPNN densities define the parametric family of conditional probability measures
\begin{equation*}
\left\{ p^\EPNNpp_{\YY\,\vert\,\XX}(\yy\,\vert\,\xx;\bftheta)\, d\yy \; ; \; \bftheta \in \curC_\bftheta \right\}\, ,
\end{equation*}
indexed by $\bftheta$. By Eqs.~\eqref{eq3.5} and \eqref{eq3.6}, minimizing the alignment component alone is equivalent to minimizing the sum of the SKM-to-EPNN divergences over the training inputs.
\subsection{Mixture target and gradient of the alignment term}
\label{Section3.3}
For a fixed training pair $(\xx^i,\yy^i)$, let $\delta_{\yy^i}$ denote the Dirac probability measure on $\RR^{n_\ppout}$ that assigns unit mass to the recorded output $\yy^i$. Integrating the negative log predictive density against this measure gives its value at $\yy^i$, exactly as in the data term of Eq.~\eqref{eq3.2}, even when the data-generating conditional probability measure allows several outputs for the same input. Let $\alpha_{\rm top}\ge 0$ and let $\lambda$ be defined by
\begin{equation}\label{eq3.7}
\lambda = \frac{\alpha_{\rm top}}{1+\alpha_{\rm top}}\in[0,1[ \, .
\end{equation}
We then define the convex mixture probability measure by
\begin{equation}\label{eq3.8}
Q_{\lambda}^{\,i}(d\bfy) = (1-\lambda)\,\delta_{\yy^i}(d\bfy) + \lambda\,P^{\SKMpp}_{\bfY\,\vert\,\XX=\xx^i}(d\bfy) \, .
\end{equation}
For a specified strictly positive probability density function $p$ on $\RR^{n_\ppout}$ and a probability measure $Q$ such that $\log p$ is $Q$-integrable, we define $\CE(Q,p)$ by
\begin{equation*}
\CE(Q,p) = -\int_{\RR^{n_\ppout}} \log p(\bfy)\,Q(d\bfy)\, .
\end{equation*}
The operational KDE in Section~\ref{Section2}-(ii) has a finite, strictly positive density value at $\yy^i$, which, together with the assumed logarithmic integrability under the SKM conditional probability measure, ensures that $\CE(Q_{\lambda}^{\,i},p^\EPNNpp_{\YY\,\vert\,\XX}(\cdot\,\vert\,\xx^i;\bftheta))$ is finite. For every finite $\alpha_{\rm top}$, the measure-theoretic KL divergence from $Q_\lambda^{\,i}$ to the EPNN predictive probability measure is infinite because $Q_\lambda^{\,i}$ assigns positive mass to the singleton $\{\yy^i\}$ and the EPNN predictive probability measure assigns it zero mass.
%
%------------Proposition 1
%
\begin{proposition}[Finite-sample convex-mixture cross-entropy representation]\label{Proposition1}
Let us fix $\alpha_{\rm top}\ge 0$ and set $\lambda$ by Eq.~\eqref{eq3.7}.
Then the objective in Eq.~\eqref{eq3.2} can be rewritten as
\begin{equation}\label{eq3.9}
\curJ^\EPNNpp(\bftheta\,;\alpha_{\rm top}) = (1+\alpha_{\rm top})\sum_{i=1}^{n_d}
\CE\,(Q_{\lambda}^{\,i}\, , p^\EPNNpp_{\YY\,\vert\,\XX}(\cdot\,\vert\,\xx^i;\bftheta) ).
\end{equation}
Moreover, since $P^{\SKMpp}_{\bfY\,\vert\,\XX=\xx^i}$ is absolutely continuous with density
$p^\SKMpp_{\bfY\,\vert\,\XX}(\cdot\,\vert\,\xx^i)$, minimizing $\curJ^\EPNNpp(\cdot\,;\alpha_{\rm top})$ is equivalent
(up to an additive constant independent of $\bftheta$) to minimizing
\begin{equation}\label{eq3.10}
\sum_{i=1}^{n_d}\left(
-\log p^\EPNNpp_{\YY\,\vert\,\XX}(\yy^i\,\vert\,\xx^i;\bftheta)
+\alpha_{\rm top}\,
\KL\!\left(
p^\SKMpp_{\bfY\,\vert\,\XX}(\cdot\,\vert\,\xx^i)\,\Vert\,
p^\EPNNpp_{\YY\,\vert\,\XX}(\cdot\,\vert\,\xx^i;\bftheta)
\right)\right).
\end{equation}
At $\alpha_{\rm top}=0$, the target in Eq.~\eqref{eq3.8} is $\delta_{\yy^i}$. As $\alpha_{\rm top}\to\infty$, it converges in total variation to $P^{\SKMpp}_{\bfY\,\vert\,\XX=\xx^i}$, and, for each fixed $\bftheta$, the objective divided by $1+\alpha_{\rm top}$ converges to $\sum_{i=1}^{n_d}\CE_i(\bftheta)$.
\end{proposition}
%
%----------------Proof of proposition 1
%
\begin{proof}
Let $p_i(\cdot)=p^\EPNNpp_{\YY\,\vert\,\XX}(\cdot\,\vert\,\xx^i\,;\bftheta)$. By definition of the cross-entropy with respect to a probability measure,
\begin{equation*}
\CE\,(\delta_{\yy^i},p_i)= -\int_{\RR^{n_\ppout}}\log p_i(\bfy)\,\delta_{\yy^i}(d\bfy)= -\log p_i(\yy^i)\, .
\end{equation*}
By linearity of $\CE(\cdot,p_i)$ in its first argument and the definition of $\lambda$, we obtain, for each $i$,
\begin{equation*}
\CE\,(\delta_{\yy^i},p_i)+\alpha_{\rm top}\CE\,(P^{\,\SKMpp}_{\bfY\,\vert\,\XX=\xx^i},p_i)
=(1+\alpha_{\rm top})\,\CE\,(Q_\lambda^{\,i},p_i)\, ,
\end{equation*}
and summing over $i$ yields Eq.~\eqref{eq3.9}.
For the second statement, we use the following standard decomposition (valid for the absolutely continuous SKM target),
\begin{equation*}
\CE\,(P^{\,\SKMpp}_{\bfY \, \vert \, \XX=\xx^i},p_i) = \mathrm{S}(p^\SKMpp_{\bfY\, \vert \,\XX}(\cdot\, \vert \,\xx^i)) +
\KL(p^\SKMpp_{\bfY\, \vert \,\XX}(\cdot\, \vert \,\xx^i)\,\,\Vert\,\,p_i )\, ,
\end{equation*}
where $\mathrm{S}(p^\SKMpp_{\bfY\, \vert \,\XX}(\cdot\, \vert \,\xx^i))$ is independent of $\bftheta$.
Since $\CE\,(P^{\,\SKMpp}_{\bfY\, \vert \,\XX=\xx^i},p_i) = \CE_i(\bftheta)$ (using Eq.~\eqref{eq3.3}), we obtain
$ \CE_i(\bftheta)= \mathrm{S}(p^\SKMpp_{\bfY\, \vert \,\XX}(\cdot\, \vert \,\xx^i)) +
\KL ( p^\SKMpp_{\bfY\,\vert\,\XX}(\cdot\, \vert \,\xx^i)\,\Vert\,p_i)$.
Substituting this identity into Eq.~\eqref{eq3.2} yields Eq.~\eqref{eq3.10} up to the  additive constant
$\alpha_{\rm top}\sum_{i=1}^{n_d} \mathrm{S}(p^\SKMpp_{\bfY\, \vert \,\XX}(\cdot\, \vert \,\xx^i))$ independent of $\bftheta$.
\end{proof}
Proposition~\ref{Proposition1} holds for every fixed training dataset for which the stated logarithmic integrability assumptions hold at each $\xx^i$. Equation~\eqref{eq3.4} approximates the integral in Eq.~\eqref{eq3.3} by averaging the negative logarithm of the EPNN predictive density over the $n_\psim$ outputs simulated from the SKM at $\xx^i$. For the resulting approximation of the objective, the cross-entropy representation in Eq.~\eqref{eq3.9} is exact when the SKM conditional probability measure in Eq.~\eqref{eq3.8} is replaced by the empirical probability measure $n_\psim^{-1}\sum_{\ell=1}^{n_\psim}\delta_{\bfy^\ell(\xx^i)}$. The population counterpart for a mixture of densities is given in Proposition~\ref{Proposition4}.\\

The following proposition adapts Eq.~(2.21) of Proposition~2 in \cite{Soize2027} to the present setting. It expresses the gradient of $\CE_i(\bftheta)$ as the expectation, under the SKM conditional probability measure at $\xx^i$, of the gradient with respect to $\bftheta$ of the negative logarithm of the operational EPNN density.
%
%------------Proposition 2
%
\begin{proposition}[Gradient of the SKM$\,\to \,$EPNN alignment term]\label{Proposition2}
Let us fix a parameter value $\bftheta$ and a training input $\xx^i$. Assume that there exist an open neighborhood of $\bftheta$ and a function
$g_i\in L^1(\RR^{n_\ppout}\, ; p^{\,\SKMpp}_{\!\bfY\,\vert\,\XX}(\bfy\,\vert\, \xx^i)\, d\bfy)$ such that, for almost every $\bfy$ with respect to the SKM conditional probability measure given $\XX=\xx^i$, the operational log density is differentiable in the parameter throughout this neighborhood and its gradient satisfies the bound
\begin{equation*}
\Vert\,  \nabla_{\bftheta'}\log p^\EPNNpp_{\YY\,\vert\,\XX}(\bfy\,\vert\,\xx^i;\bftheta')\,\Vert\,  \le \, g_i(\bfy)
\quad \text{for every }\bftheta'\text{ in this neighborhood}\, .
\end{equation*}
Under the logarithmic integrability assumed above, we have
\begin{equation}\label{eq3.11}
\nabla_{\bftheta}\, \CE_i(\bftheta)
= -\,E^{\SKMpp}_{\bfY\vert \XX=\xx^i} \{\nabla_{\bftheta} \log p^\EPNNpp_{\YY\,\vert\,\XX}(\bfY \,\vert\, \xx^i;\bftheta)\}.
\end{equation}
In particular, if $p^\EPNNpp_{\YY\,\vert\,\XX}(\cdot\,\vert\,\xx^i;\bftheta) = p^\SKMpp_{\bfY\,\vert\,\XX}(\cdot\,\vert\,\xx^i)$, then $\nabla_{\bftheta}\, \CE_i(\bftheta)=\bfzero$.
\end{proposition}
%
%----------------Proof of proposition 2
%
\begin{proof}
Differentiate the definition
$\CE_i(\bftheta)=-\int_{\RR^{n_\ppout}} p^{\SKMpp}_{\bfY\,\vert\,\XX}(\bfy\,\vert\, \xx^i)\,
\log p^\EPNNpp_{\YY\,\vert\,\XX}(\bfy\,\vert\,\xx^i\,;\bftheta)\, d\bfy$
under the integral sign by the stated local domination. The resulting integral is the expectation in Eq.~\eqref{eq3.11} with respect to the SKM conditional probability measure given $\XX=\xx^i$. When the two conditional densities coincide, Eq.~\eqref{eq3.5} and the nonnegativity of the KL divergence imply that $\CE_i$ attains a minimum at this interior parameter value, where its gradient therefore vanishes.
\end{proof}
\subsection{Determining the SKM alignment coefficient $\alpha_{\rm{top}}$}
\label{Section3.4}
The scalar $\alpha_{\rm{top}}$ controls the balance between fidelity
to the data and alignment with the SKM-induced conditional density.  For $\alpha_{\rm top}=0$, training reduces to classical
inference using the cost function defined by Eq.~\eqref{eq3.2}. As $\alpha_{\rm top}$ increases, the weight $\lambda$ assigned to the SKM conditional probability measure in Eq.~\eqref{eq3.8} approaches one.
For finite $\alpha_{\rm top} >0 $, the mixture in Eq.~\eqref{eq3.8} gives positive weight to both the Dirac measure at the observed output $\yy^i$ and the SKM conditional probability measure at $\xx^i$, even when the latter differs from the data-generating conditional probability measure at that input.
To set $\alpha_{\rm top}$ without a separate validation set or an outer optimization loop, we use
the SKM samples already used in Eq.~\eqref{eq3.4}
and compute a single scale-matching value $\alpha_0$. Let $\bftheta_\pref$ denote a reference hyperparameter obtained for instance from a short trial-based optimization with $\alpha_{\rm top} = 0$. We first compute the empirical means of the data negative log-likelihood and of the alignment term
at this reference point,
\begin{equation}\label{eq3.12}
\overline L_{\rm data}(\bftheta_\pref) = \frac{1}{n_d} \sum_{i=1}^{n_d} -\log p^\EPNNpp_{\YY\vert\XX}(\yy^i \,\vert \,\xx^i\, ; \bftheta_{\pref})
\quad , \quad
\overline L_{\rm align}(\bftheta_\pref) = \frac{1}{n_d} \sum_{i=1}^{n_d} \CE_i(\bftheta_\pref) \, ,
\end{equation}
where $\CE_i$ is defined in Eq.~\eqref{eq3.3} and estimated by Eq.~\eqref{eq3.4}. As in \cite{Soize2027}, we apply the scaling chosen for each output component to the corresponding component of the observed targets, the SKM outputs, and the EPNN predictions before computing $\overline L_{\rm data}(\bftheta_\pref)$ and $\overline L_{\rm align}(\bftheta_\pref)$.
We then set
\begin{equation}\label{eq3.13}
\alpha_0 = \frac{\overline L_{\rm data}(\bftheta_\pref)}{\overline L_{\rm align}(\bftheta_\pref)} \, ,
\end{equation}
so that the two weighted contributions to $\curJ^\EPNNpp$ are equal at $\bftheta_\pref$.
Both reference means are assumed strictly positive in the chosen observation coordinates. This is a condition on the scale-matching prescription. Under a common rescaling $\yy\mapsto a\yy$, $a>0$, the same quantity $n_\ppout\log a$ is added to both means, so their ratio generally changes. We simply fix
\begin{equation}\label{eq3.14}
\alpha_{\rm top}:= \alpha_0 \, ,
\end{equation}
thereby keeping the balance between data fidelity and SKM $\,\to \,$ EPNN alignment controlled by the scale-matching
construction above.
\section{Mathematical structure of the epistemological projection}
\label{Section4}
\subsection{Conditional probability measure space and admissible reference family}
\label{Section4.1}
Let $P_\XX(d\xx)$ denote the probability measure of the input random vector $\XX$ on $\RR^{n_\ppin}$. For $P_\XX$-almost all $\xx$, the SKM specifies an admissible conditional probability measure $P^{\,\SKMpp}_{\!\bfY \,\vert\, \XX}(d\bfy\,\vert\, \xx)$ on $\RR^{n_\ppout}$, assumed absolutely continuous with respect to the Lebesgue measure $d\bfy$ and therefore represented by a conditional PDF $p^\SKMpp_{\bfY \,\vert\, \XX}(\bfy \,\vert\, \xx)$. The collection
\begin{equation} \label{eq4.1}
\left\{ P^\SKMpp_{\bfY\,\vert\,\XX}(d\bfy\,\vert\,\xx) =  p^\SKMpp_{\bfY \,\vert\, \XX}(\bfy \,\vert\, \xx) \, d\bfy \,;\, \xx \in \RR^{n_\ppin} \right\}
\end{equation}
defines an admissible reference family of conditional probability measures induced by the structured knowledge base $\curK$ and the admissibility policy encoded therein. Population functionals are independent of the version of this kernel on a $P_\XX$-null set. For a specified deterministic query, the value used is the one assigned by the SKM construction in Section~\ref{Section2}-(i).
\subsection{EPNN parametric family of conditional densities}
\label{Section4.2}
For each $\bftheta \in \curC_\bftheta$, Eq.~\eqref{eq2.5} defines the exact conditional probability measure of the output of the random operator. The family used for optimization consists of the operational predictive densities of Section~\ref{Section2}-(ii). With the underlying Monte Carlo random numbers fixed across evaluations, each estimate
$p^\EPNNpp_{\YY\,\vert\,\XX}(\yy\,\vert\,\xx\,;\bftheta)$ is taken to be jointly Borel measurable in $(\xx,\yy)$ and is strictly positive on $\RR^{n_\ppout}$ under the stated positivity conditions. For fixed $n_\ppin$ and $n_\ppout$, the set
\begin{equation}\label{eq4.2}
\curM_{\EPNNpp} = \left\{ p^\EPNNpp_{\YY\,\vert\,\XX}(\cdot\,\vert\,\cdot\,;\bftheta) \,;\, \bftheta\in\curC_\bftheta \right\}
\end{equation}
is a family of conditional probability density functions  indexed by the finite-dimensional vector $\bftheta$. We leave open whether this family of conditional probability density functions forms a statistical manifold \cite{Amari1998}. The variational results below use only the parametric family in Eq.~\eqref{eq4.2}.
\subsection{Information projection interpretation}
\label{Section4.3}
Define the pointwise Kullback--Leibler divergence, for $P_\XX$-almost all $\xx$,
\begin{equation}\label{eq4.3}
\KL_\xx(\bftheta) = \KL  (p^\SKMpp_{\bfY\,\vert\,\XX}(\cdot\,\vert\,\xx)\,\,\Vert\,\, p^\EPNNpp_{\YY\,\vert\,\XX}(\cdot\,\vert\,\xx\, ;\bftheta) )\, .
\end{equation}
Because $p^\EPNNpp_{\YY\,\vert\,\XX}(\cdot\,\vert\,\xx\,;\bftheta)$ is strictly positive (in the operational sense of Section~\ref{Section2}-(ii)), $\KL_\xx(\bftheta)$ is finite whenever
$\int_{\RR^{n_\ppout}} p^\SKMpp_{\bfY\,\vert\,\XX}(\bfy\,\vert\,\xx) \,\, \vert \log p^\SKMpp_{\bfY\,\vert\,\XX}(\bfy\,\vert\,\xx) \vert\,d\bfy < \infty$ and
$\int_{\RR^{n_\ppout}} p^\SKMpp_{\bfY\,\vert\,\XX}(\bfy\,\vert\,\xx) \,\, \vert \log p^\EPNNpp_{\YY\,\vert\,\XX}(\bfy\,\vert\,\xx\,;\bftheta) \vert\,d\bfy < \infty$, and
\begin{equation}\label{eq4.4}
\KL_\xx(\bftheta) = -\mathrm{S}(p^\SKMpp_{\bfY\,\vert\,\XX}(\cdot\,\vert\,\xx)) +
\CE\,(p^{\,\SKMpp}_{\bfY\,\vert\,\XX}(\cdot\,\vert\,\xx),\,p^\EPNNpp_{\YY\,\vert\,\XX}(\cdot\,\vert\,\xx\,;\bftheta))\, ,
\end{equation}
where the Shannon entropy term depends only on the SKM. Since the same $\bftheta$ is used at every input, minimizing the SKM alignment term alone is equivalent to minimizing $\sum_{i=1}^{n_d}\KL_{\xx^i}(\bftheta)$ and, at the population level under logarithmic integrability, $E_{\XX}\{\KL_{\XX}(\bftheta)\}$. When the minimum is attained, this gives a KL projection of the SKM kernel onto $\curM_{\EPNNpp}$ with the model in the second argument. The full empirical objective also includes the observed targets, as in Proposition~\ref{Proposition1}.
\subsection{Existence of a minimizer for the empirical objective}
\label{Section4.4}
The empirical objective $\curJ^\EPNNpp(\bftheta\, ;\alpha_{\rm top})$ in Eq.~\eqref{eq3.2} is considered for a fixed training dataset and a fixed operational predictive family. Compact admissible hyperparameter sets are constructed in Eqs.~(4.28) and (4.29) of \cite{Soize2027}. The existence argument below uses lower semicontinuity of the negative log predictive density at each observed output and the corresponding cross-entropy $\CE_i(\bftheta)$.
%
%------------------------------Proposition 3
%
\begin{proposition}[Existence of a minimizer for the empirical objective under lower semicontinuity]\label{Proposition3}
Let us fix $\alpha_{\rm top}\ge 0$ and assume that $\curC_\bftheta$ is nonempty and compact. Assume that, for each $i\in\{1,\ldots,n_d\}$, the maps
\begin{equation*}
\bftheta\mapsto -\log p^\EPNNpp_{\YY\,\vert\,\XX}(\yy^i\,\vert\,\xx^i;\bftheta) \quad\text{and}\quad \bftheta\mapsto \CE_i(\bftheta)
\end{equation*}
are real-valued and lower semicontinuous on $\curC_\bftheta$. Then the empirical objective
$\bftheta\mapsto \curJ^\EPNNpp(\bftheta\, ;\alpha_{\rm top})$ is lower semicontinuous on $\curC_\bftheta$ and therefore admits at least one minimizer $\bftheta^\star\in\curC_\bftheta$.
\end{proposition}
%
%------------------------------Proof Proposition 3
%
\begin{proof}
For $\alpha_{\rm top}\ge 0$, each term
\begin{equation*}
\bftheta\mapsto -\log p^\EPNNpp_{\YY\,\vert\,\XX}(\yy^i\,\vert\,\xx^i;\bftheta) +\alpha_{\rm top}\,\CE_i(\bftheta)
\end{equation*}
is lower semicontinuous on $\curC_\bftheta$ as a nonnegative linear combination of lower semicontinuous functions. Since $\curJ^\EPNNpp(\cdot\,;\alpha_{\rm top})$ is a finite sum of such terms, it is lower semicontinuous on $\curC_\bftheta$. A lower semicontinuous real-valued function on a compact set attains its minimum, which yields the existence of $\bftheta^\star\in\curC_\bftheta$.
\end{proof}

\noindent Proposition~\ref{Proposition1} gives the limit of the normalized objective as $\alpha_{\rm top}\to\infty$ for each fixed $\bftheta$. To study the minimizers in this limit, let $\widehat{\bftheta}$ be a fixed minimizer of $\sum_{i=1}^{n_d}\CE_i(\bftheta)$ on $\curC_\bftheta$ and, for each $\alpha_{\rm top}>0$, let $\bftheta^\star_{\alpha_{\rm top}}$ minimize $\curJ^\EPNNpp(\cdot\,;\alpha_{\rm top})$ on the same set. Both minima are attained under the assumptions of Proposition~\ref{Proposition3}. Since $\curJ^\EPNNpp(\bftheta\,;0)$ is the negative log-likelihood of the observed outputs, comparing the objective in Eq.~\eqref{eq3.2} at $\bftheta^\star_{\alpha_{\rm top}}$ and $\widehat{\bftheta}$ yields
\begin{equation*}
0 \, \leq \,\sum_{i=1}^{n_d} \bigl(\CE_i(\bftheta^\star_{\alpha_{\rm top}})-\CE_i(\widehat{\bftheta})\bigr)
\, \leq \, \frac{1}{\alpha_{\rm top}} \, \Big( \, \curJ^\EPNNpp(\widehat{\bftheta}\,;0) - \min_{\bftheta\in\curC_\bftheta}\curJ^\EPNNpp(\bftheta\,;0) \,\Big ) \, .
\end{equation*}
The quantity in parentheses is finite and independent of $\alpha_{\rm top}$, so the upper bound tends to zero as
$\alpha_{\rm top}\to\infty$. Since $\bftheta\mapsto\sum_{i=1}^{n_d}\CE_i(\bftheta)$ is lower semicontinuous, every accumulation point of $\bftheta^\star_{\alpha_{\rm top}}$ as $\alpha_{\rm top}\to\infty$ minimizes this sum on $\curC_\bftheta$.
\subsection{Population target and projection of a convex mixture onto the EPNN family}
\label{Section4.5}
Proposition~\ref{Proposition1} gives an exact identity for a fixed sample. Its population counterpart adapts Proposition~1 and Eq.~(2.20) of \cite{Soize2027} to the SKM and describes the expected contribution of one training pair to the objective in Eq.~\eqref{eq3.2} under the joint probability measure of the training input and output.
\paragraph{(i) Data-generating conditional probability measure}
Let $P^{\Data}_{\bfY\,\vert\,\XX}(d\bfy\,\vert\,\xx)$ denote the (generally unknown) conditional probability measure on $\RR^{n_\ppout}$ that generates admissible targets $\yy$ given $\XX=\xx$ in the construction of the training dataset $\curD_{\trainingp}$ (Section~\ref{Section3.1}).
Assume that this measure is absolutely continuous and can be written as
$P^{\Data}_{\bfY\,\vert\,\XX}(d\bfy\,\vert\,\xx) = p^{\Data}_{\bfY\,\vert\,\XX}(\bfy\,\vert\,\xx)\, d\bfy$.
This additional density assumption restricts the population result to targets whose conditional probability measure given the input admits a density. For example, when an admissible target is a deterministic summary given the query, the conditional probability measure of the target is a Dirac measure and the finite-sample representation in Proposition~\ref{Proposition1} still applies.
\paragraph{(ii) Population objective}
For a fixed $\alpha_{\rm top}$, the SKM and the operational predictive family are fixed independently of the sample of training pairs in Section~\ref{Section3.1}. For each $\bftheta\in\curC_\bftheta$, assume that the log predictive density is measurable and absolutely integrable under each of the two joint probability measures $P_\XX(d\xx)\,P^{\Data}_{\bfY\,\vert\,\XX}(d\bfy\,\vert\,\xx)$ and $P_\XX(d\xx)\,P^{\SKMpp}_{\bfY\,\vert\,\XX}(d\bfy\,\vert\,\xx)$. By conditioning on $\XX$, the expectation of $n_d^{-1}\curJ^\EPNNpp(\bftheta\,;\alpha_{\rm top})$ is then
\begin{equation}\label{eq4.5}
\curJ^{\EPNNpp}_{\rm pop}(\bftheta\,;\alpha_{\rm top}) =
E_{\XX}\Big\{ \CE (p^{\Data}_{\bfY\,\vert\,\XX}(\cdot\,\vert\,\XX)\, ,\,p^\EPNNpp_{\YY\,\vert\,\XX}(\cdot\,\vert\,\XX\,;\bftheta) ) +
\alpha_{\rm top}\,\CE (p^\SKMpp_{\bfY\,\vert\,\XX}(\cdot\,\vert\,\XX)\,,\,p^\EPNNpp_{\YY\,\vert\,\XX}(\cdot\,\vert\,\XX\,;\bftheta))\Big\} \, .
\end{equation}
%
%---------------------Proposition 4
%
\begin{proposition}[Population-level projection of a convex mixture onto the EPNN family]\label{Proposition4}
Let us fix $\alpha_{\rm top} \geq 0$ and set $\lambda = \alpha_{\rm top}/(1+\alpha_{\rm top})\in[0,1[$.
For $P_\XX$-almost all $\xx$, define the convex mixture density
\begin{equation}\label{eq4.6}
q_{\lambda}(\cdot\,\vert\,\xx) = (1-\lambda)\,p^{\Data}_{\bfY\,\vert\,\XX}(\cdot\,\vert\,\xx) +
\lambda\,p^\SKMpp_{\bfY\,\vert\,\XX}(\cdot\,\vert\,\xx)\, .
\end{equation}
Then the population objective in Eq.~\eqref{eq4.5} can be rewritten as
\begin{equation}\label{eq4.7}
\curJ^{\EPNNpp}_{\rm pop}(\bftheta\,;\alpha_{\rm top}) = (1+\alpha_{\rm top})\,E_{\XX}\Big\{
\CE\, \big(q_{\lambda}(\cdot\,\vert\,\XX)\,,\,p^\EPNNpp_{\YY\,\vert\,\XX}(\cdot\,\vert\,\XX\,;\bftheta)\big)
\Big\}.
\end{equation}
In addition, let us assume that $E_\XX\{\int_{\RR^{n_\ppout}} q_\lambda(\bfy\,\vert\,\XX)\,\,\vert\log q_\lambda(\bfy\,\vert\,\XX)\vert\,d\bfy\} < \infty$, with $0 \,\vert \log 0 \vert = 0$. Then minimizing $\curJ^{\EPNNpp}_{\rm pop}(\cdot\,;\alpha_{\rm top})$ is equivalent to minimizing
\begin{equation}\label{eq4.8}
E_{\XX}\Big\{
\KL\big(q_{\lambda}(\cdot\,\vert\,\XX)\,\Vert\,p^\EPNNpp_{\YY\,\vert\,\XX}(\cdot\,\vert\,\XX\,;\bftheta)\big)
\Big\} \, .
\end{equation}
At $\alpha_{\rm top}=0$, the mixture density equals $p^{\Data}_{\bfY\,\vert\,\XX}$. For $P_\XX$-almost all $\xx$, the total variation distance between the conditional probability measure with density $q_\lambda(\cdot\,\vert\,\xx)$ and the SKM conditional probability measure satisfies
\begin{equation}\label{eq4.9}
\sup_A \left\vert \int_A q_\lambda(\bfy\,\vert\,\xx)\,d\bfy - P^{\SKMpp}_{\bfY\,\vert\,\XX}(A\,\vert\,\xx) \right\vert \,\leq \, 1-\lambda
= \frac{1}{1+\alpha_{\rm top}} \, ,
\end{equation}
where the supremum is taken over all Borel subsets $A$ of $\RR^{n_\ppout}$. This distance therefore tends to zero as $\alpha_{\rm top}\to\infty$.
\end{proposition}
%
%----------------------------- Proof of Proposition 4
%
\begin{proof}
By linearity of $\CE(\cdot,p)$ in its first argument and $\lambda=\alpha_{\rm top}/(1+\alpha_{\rm top})$, we have, for $P_\XX$-almost all $\xx$,
\begin{equation}\label{eq4.10}
\CE \big(p^{\Data}_{\bfY\,\vert\,\XX}(\cdot\,\vert\,\xx),p\big)
+\alpha_{\rm top}\,\CE \big(p^\SKMpp_{\bfY\,\vert\,\XX}(\cdot\,\vert\,\xx),p\big)
= (1+\alpha_{\rm top})\,\CE \big(q_\lambda(\cdot\,\vert\,\xx),p\big) \, ,
\end{equation}
with $p = p^\EPNNpp_{\YY\,\vert\,\XX}(\cdot\,\vert\,\xx\, ;\bftheta)$. Taking expectation with respect to $\XX$ yields Eq.~\eqref{eq4.7}.
Under the additional entropy assumption, the identity $\CE(q,p)=\mathrm{S}(q) + \KL(q\,Vert\, p)$ shows that $\curJ^{\EPNNpp}_{\rm pop}(\bftheta\,;\alpha_{\rm top})/(1+\alpha_{\rm top})$ differs from Eq.~\eqref{eq4.8} by the finite constant $E_\XX\{\mathrm{S}(q_\lambda(\cdot\,\vert\,\XX))\}$, independent of $\bftheta$. By Eq.~\eqref{eq4.6}, the total variation distance in Eq.~\eqref{eq4.9} equals $1-\lambda$ times the total variation distance between the data and SKM conditional probability measures at $\xx$. The latter distance is at most one.
\end{proof}
%
%--------------------- End proof of Proposition 4

For each fixed $\bftheta$, the absolute integrability assumption and the independent, identically distributed training pairs yield almost sure convergence of $n_d^{-1}\curJ^\EPNNpp(\bftheta\,;\alpha_{\rm top})$ to Eq.~\eqref{eq4.5}. When Eq.~\eqref{eq3.14} determines the weight from the same sample, the fixed-weight expectation identity does not apply directly. For each fixed $\bftheta$, the sample means of $-\log p^\EPNNpp_{\YY\,\vert\,\XX}(\yy^i\,\vert\,\xx^i;\bftheta)$ and $\CE_i(\bftheta)$ converge almost surely to their respective expectations as $n_d\to\infty$. If the estimated coefficient $\alpha_{\rm top}$ converges almost surely to a finite constant, it follows that $n_d^{-1}\curJ^\EPNNpp(\bftheta\,;\alpha_{\rm top})$ converges almost surely to the population objective in Eq.~\eqref{eq4.5} evaluated at that constant. If the SKM is estimated from the training pairs themselves, its estimation error must also be controlled before applying this argument. Uniform convergence over $\curC_\bftheta$ and consistency of empirical minimizers require further assumptions.
\paragraph{Misspecification and pseudo-true parameter}
The entire conditional density $q_\lambda(\cdot\,\vert\,\cdot)$ need not belong to the EPNN family $\curM_{\EPNNpp}$ in Eq.~\eqref{eq4.2}, even up to $P_\XX$-null sets of inputs. In this possibly misspecified setting \cite{White1982}, Eq.~\eqref{eq4.8} uses a common parameter for all inputs. When its infimum is attained, a corresponding pseudo-true parameter satisfies
\begin{equation}\label{eq4.11}
\bftheta_\lambda^\star \, \in \, \arg\min_{\bftheta\in\curC_\bftheta}
E_{\XX}\{\KL(q_\lambda(\cdot\,\vert\,\XX)\,\,\Vert \,\,p^\EPNNpp_{\YY\,\vert\,\XX}(\cdot\,\vert\,\XX\,;\bftheta))\} \, .
\end{equation}
For example, lower semicontinuity of the population criterion in Eq.~\eqref{eq4.8} on a nonempty compact $\curC_\bftheta$ suffices for attainment. The irreducible approximation error is
$\inf_{\bftheta\in\curC_\bftheta}E_{\XX}\{\KL(q_\lambda(\cdot\,\vert\,\XX)\,\,\Vert \,\, p^\EPNNpp_{\YY\,\vert\,\XX}(\cdot\,\vert\,\XX;\bftheta))\}$.
Additional geometric properties (e.g., uniqueness or Pythagorean identities) require further structural assumptions on $\curM_{\EPNNpp}$ (such as convexity in the space of conditional measures or exponential-family structure).
\section{Epistemological grafting protocol}
\label{Section5}
For a prompt and its context, the deterministic map $\Psi$ yields the query $\xx$ and the deterministic map $\Phi$ sends each candidate text to an observation $\yy$. At $\xx$ the SKM specifies the conditional probability measure $P^{\SKMpp}_{\bfY\,\vert\,\XX}(d\bfy\,\vert\,\xx)$, while the fitted EPNN supplies the operational density $p^\EPNNpp_{\YY\,\vert\,\XX}(\yy\,\vert\,\xx\,;\bftheta)$ obtained from the data and SKM terms in Eq.~\eqref{eq3.2}. Grafting uses this conditional probability density function to weight proposals in observation space.
Let $Q^{\LLMpp}(d\yy\,\vert\,\xx)$ denote the conditional probability measure of the proposal given the query representation. For each prompt and its context, the LLM and the map $\Phi$ induce a probability measure on the observation space. Given a distribution of prompts and contexts, $Q^{\LLMpp}(d\yy\,\vert\,\xx)$ is the average of these measures with respect to the conditional distribution of the prompt--context pairs given $\xx$. If all pairs with the same representation $\xx$ induce the same probability measure, then $Q^{\LLMpp}(d\yy\,\vert\,\xx)$ equals that common measure. For a specified context with its own proposal measure, the same construction below applies directly to that measure, with the weight evaluated at its query representation. The deterministic image of finite text strings over a countable vocabulary is countable, so the resulting proposal measure is atomic. A continuous proposal in this setting is a separately specified regularization of the mapped outputs.
We use $Q^{\LLMpp}(d\yy\,\vert\,\xx)$ to denote either the original conditional proposal measure or a chosen regularization of that measure. For a nonnegative, jointly Borel measurable weight $w(\yy,\xx\,;\bftheta)$, the reweighted conditional probability measure is given by
\begin{equation*}
\widetilde Q(d\yy\,\vert\,\xx)
= Z(\xx\,;\bftheta)^{-1}\,w(\yy,\xx\,;\bftheta)\,Q^{\LLMpp}(d\yy\,\vert\,\xx)
\quad , \quad
Z(\xx\,;\bftheta)=\int_{\RR^{n_\ppout}} w(\yy,\xx\,;\bftheta)\,Q^{\LLMpp}(d\yy\,\vert\,\xx)\, ,
\end{equation*}
whenever the normalizing constant is positive and finite. For an absolutely continuous proposal with density $q^\LLMpp(\yy\,\vert\,\xx)$, the controlled density is therefore
\begin{equation}\label{eq5.1}
\tilde q(\yy\,\vert\,\xx) = Z(\xx\, ;\bftheta)^{-1} \, q^\LLMpp(\yy\,\vert\,\xx)\, w(\yy,\xx\,;\bftheta)  \, ,
\end{equation}
with normalizing constant
\begin{equation*}
Z(\xx\, ;\bftheta)=\int_{\RR^{n_\ppout}} q^\LLMpp(\yy\,\vert\,\xx)\, w(\yy,\xx\,;\bftheta)\, d\yy \, ,
\end{equation*}
where both densities refer to Lebesgue measure in the prescribed observation coordinates. One possible weight is the operational predictive density itself,
\begin{equation}\label{eq5.2}
w(\yy,\xx\, ;\bftheta) = p^\EPNNpp_{\YY\,\vert\,\XX}(\yy\,\vert\,\xx\,;\bftheta) \, ,
\end{equation}
whose value is defined at every candidate, including atoms of the proposal. This choice depends on the prescribed coordinates. Under a smooth invertible change of observation coordinates, a predictive density acquires a Jacobian factor that can vary across candidates. More generally, the weight $w(\yy,\xx\,;\bftheta)$ may be a function of both the EPNN and SKM densities, provided that its values are specified on a set of full proposal measure.
For every Borel set $A\subset\RR^{n_\ppout}$, the map $\xx\mapsto Q^{\LLMpp}(A\,\vert\,\xx)$ is Borel measurable. Since $w$ is nonnegative and jointly Borel measurable, its integral $Z(\xx\,;\bftheta)$ is Borel measurable in $\xx$ for each fixed $\bftheta$, as is the integral restricted to $A$. To define the conditional probability measure $\widetilde Q(d\yy\,\vert\,\xx)$ by normalization, we require that, for $P_\XX$-almost all $\xx$,
\begin{equation}\label{eq5.3}
0 < Z(\xx\,;\bftheta) < +\infty \, .
\end{equation}
For such $\xx$, the Radon--Nikodym derivative of $\widetilde Q(\cdot\,\vert\,\xx)$ with respect to $Q^{\LLMpp}(\cdot\,\vert\,\xx)$ is $w(\cdot,\xx\,;\bftheta)/Z(\xx\,;\bftheta)$. A prescribed target probability measure is recovered exactly if and only if it is absolutely continuous with respect to the proposal and the normalized weight equals its Radon--Nikodym derivative almost everywhere under the proposal. When the target and the proposal have densities with respect to Lebesgue measure, the Radon--Nikodym derivative is the ratio of the target density to the proposal density wherever the latter is positive. For an atomic text proposal, every attainable target is concentrated on the proposal atoms, so the derivative at each atom is simply its target mass divided by its proposal mass. An absolutely continuous SKM target therefore requires a proposal that dominates it, such as a regularized proposal with a strictly positive density.
The strictly positive weight in Eq.~\eqref{eq5.2} preserves the null sets of the proposal, so a measurable set with positive proposal probability retains positive probability after reweighting even when the admissibility policy excludes it. To assign zero probability to such a set, the weight must vanish there almost everywhere with respect to the proposal.
At inference time, the output probability measure depends on the rule used to rank, filter, or reweight the candidates.
\begin{itemize}
\item[(a)] \emph{Ranking candidate outputs.} Candidates $\yy^{(k)}$ may be ordered by
     $\log p^\EPNNpp_{\YY\,\vert\,\XX}(\yy^{(k)}\,\vert\,\xx\, ;\bftheta)$ or by another Borel measurable real-valued function. For a finite list of candidates and a measurable rule for breaking ties, the conditional probability measure of the selected candidate generally differs from $\widetilde Q$.
\item[(b)] \emph{Accept--reject filtering.} For a fixed query $\xx$, suppose that candidates are generated independently from $Q^{\LLMpp}(\cdot\,\vert\,\xx)$. If we retain only those that fall in a measurable region $A$ of high credibility with $Q^{\LLMpp}(A\,\vert\,\xx)>0$, the accepted candidates follow the proposal distribution conditioned on $A$. This corresponds to assigning weight one inside $A$ and zero outside. More generally, if $w(\cdot,\xx\,;\bftheta)$ is nonnegative and bounded above by a constant $M>0$, we can accept each candidate $\yy$ with probability $w(\yy,\xx\,;\bftheta)/M$. Under the normalization condition in Eq.~\eqref{eq5.3}, the accepted candidates then have conditional probability measure $\widetilde Q(\cdot\,\vert\,\xx)$.
\item[(c)] \emph{Importance reweighting.} For independent proposal draws, normalized weights proportional to $w(\yy^{(k)},\xx\,;\bftheta)$ give almost surely consistent estimates of expectations of bounded Borel functions under $\widetilde Q$ as the sample size increases \cite{SmithGelfand1992}. On an explicitly enumerated finite proposal support, the exact controlled masses are proportional to the proposal masses multiplied by their respective weights.
\end{itemize}
\noindent The epistemological interpretation of these operations depends on the admissibility criteria used to construct the SKM and on which properties of a candidate text can be determined from its observation vector $\yy = \Phi(\text{text})$.
\section{Conclusions: scope, limitations, and possible extensions}
\label{Section6}
\subsection{Scope of the proposed framework}
\label{Section6.1}
Our aim is to incorporate a specified admissibility policy into the conditional probability measure of the output of a generative system. Improving the language model itself and calibrating its uncertainty are different objectives.
The contribution is conceptual and architectural, and consists in separating linguistic generation from the probabilistic assessment of admissibility through the introduction of an external stochastic operator aligned with a knowledge-induced conditional probability measure. The Large Language Model is treated strictly as a conditional generator of representations, while epistemological control is delegated to a probabilistic operator acting at the level of conditional probability measures.
The graft acts through conditional probability measures in observation space and therefore applies to different LLM architectures and needs no access to the internal weights, gradients, or training procedure.
In particular, the population objective fits the EPNN conditional densities to the data--SKM mixture in the Kullback--Leibler sense. At inference, the weight $w(\yy,\xx\,;\bftheta)$ derived from the predictive density can change the relative probabilities of the LLM proposals. Exact recovery of a prescribed probability measure requires the additional relation between the proposal, target, and weight described in Section~\ref{Section5}.
\subsection{Limitations}
\label{Section6.2}
We have not conducted numerical experiments with large language models (LLMs). The goal of this work is to focus on a probabilistic formulation of epistemological control, rather than on computational performance.
The SKM enters the analysis through the admissible conditional measures it supplies. In an application one might use a kernel density estimate, a parametric model, or a mixture, depending on the knowledge available.
A second limitation is intrinsic to the representational structure of the proposed theoretical framework, for which epistemological control is relative to the pair of deterministic mappings $(\Psi, \Phi)$ as well as to the admissibility policy encoded within the SKM.
If a property of the generated text that is relevant to admissibility cannot be expressed as a measurable function of the observation vector $\yy = \Phi(\text{text})$, or if the SKM itself is misspecified, the resulting control may be mathematically well posed yet epistemologically incomplete. The framework therefore transfers part of the modeling burden from the internal LLM to the construction of the deterministic representations and of the admissible family of conditional probability measures.
We adopt the stochastic network architecture described in \cite{Soize2026a,Soize2027} and focus here on how the EPNN predictive density is used to weight the proposed outputs.
\subsection{Possible directions for extensions}
\label{Section6.3}
The framework suggests several directions for further work, some concerning the probabilistic model and others concerning its use in applications.

(i) Study of how perturbations of the SKM conditional density affect the EPNN predictive densities selected by minimizing Eq.~\eqref{eq4.8}, with the data-generating conditional density and $\alpha_{\rm top}$ held fixed \cite{White1982,Chouzenoux2019}.

(ii) Analysis of the local geometry of the EPNN family of conditional densities defined in Eq.~\eqref{eq4.2}, in particular to determine where in the admissible parameter set the Fisher information matrix is well defined and positive definite \cite{Amari1998,Guilmeau2024}.

(iii) Investigation of alternative divergence functionals beyond Kullback--Leibler alignment \cite{Guilmeau2024,HammKorzeniowski2024}.

(iv) Implementation studies integrating the framework with concrete LLM architectures.

The present formulation gives a mathematical starting point for studying these questions and for testing the proposed architecture in applications.
\section*{CRediT authorship contribution statement}
Christian Soize: Conceptualization, Methodology, Writing.

\section*{Declaration of competing interest}
The author declares that they have no known competing financial interests or personal relationships that could have appeared to influence the work reported in this paper.

%-------- REFERENCES-----------------------------------------------------------------

\end{document}